\documentclass{article}

\PassOptionsToPackage{numbers, sort&compress}{natbib}

 \usepackage[dblblindworkshop, final]{neurips_2026}
\workshoptitle{(i) \textbf{AIDaR}: AI Data Readiness for Scientific Discovery (Oral) \& (ii) \textbf{XAI4Science}: Knowledge Discovery and Trust through Interpretable Foundation Models}

\usepackage[utf8]{inputenc} 
\usepackage[T1]{fontenc}    
\usepackage{hyperref}       
\usepackage{url}            
\usepackage{booktabs}       
\usepackage{amsfonts}       
\usepackage{nicefrac}       
\usepackage{microtype}      
\usepackage{xcolor}         
\usepackage{graphicx}
\usepackage{comment}
\usepackage{enumitem}
\usepackage{amsmath}
\usepackage{placeins}

\makeatletter
\newcommand{\todo}[1]{\textcolor{red}{#1}\@latex@warning{TODO: #1}}
\makeatother
\newcommand{\PathoReview}[1]{%
    \todo{[TODO Pathology Review]}%
}

\title{Evaluating and Improving Concept Prediction Models for Histopathological Discovery}

\author{%
    \textbf{Julius Hense}$^{1,2,\ast}$ \quad
    \textbf{Daniel Coelho de Castro}$^{3}$ \quad
    \textbf{Shruthi Bannur}$^{3}$ \\
    \textbf{Farnoush Rezaei Jafari}$^{1,2,\ast}$ \quad
    \textbf{Daniel Shao}$^{5,\ast}$ \quad
    \textbf{Eric Zimmermann}$^{4}$ \quad
    \textbf{Kristen Severson}$^{4}$ \\
    \textbf{Drew Williamson}$^{6}$ \quad
    \textbf{Stephanie Hyland}$^{3}$ \quad
    \textbf{Tristan Lazard}$^{3,\dagger}$ \quad
    \textbf{Kenza Bouzid}$^{3,\dagger}$ \\
    $^{1}$Berlin Institute for the Foundations of Learning and Data, Berlin, Germany \\
    $^{2}$Machine Learning Group, Technische Universität Berlin, Berlin, Germany \\
    $^{3}$Microsoft Research, Cambridge, UK \\
    $^{4}$Microsoft Research, Cambridge, MA, USA \\
    $^{5}$Harvard--MIT Division of Health Sciences and Technology, Cambridge, MA, USA \\
    $^{6}$Department of Pathology \& Laboratory Medicine, Emory University School of Medicine,\\Atlanta, GA, USA \\[0.35em]
    $^{\ast}$Work done during an internship at Microsoft Research. \\
    $^{\dagger}$Equal supervision. \\
    $^{\textdaggerdbl}$Corresponding authors: \{ kenza.bouzid, t-tlazard \}@microsoft.com
}

\begin{document}

\maketitle

\begin{abstract}
Histopathology models predict molecular alterations, patient outcomes, and treatment responses with remarkable accuracy. Although interpretability techniques can expose image regions relevant to the model predictions, translating such visual information into human-interpretable biomarkers remains challenging. A promising approach is to use a contrastive vision--language model (VLM) with a pathology-specific concept bank to predict the presence of pre-defined concepts in relevant image patches. To evaluate this approach, we introduce a new concept prediction benchmark called \textbf{HistoConceptBench} and assess three VLMs. Our analysis suggests that concept co-activation connected to the geometry of the image embedding space is a major barrier to reliable discovery. We then explore methods to improve concept prediction and find that combining finetuning with sparsification enhances concept predictability at low co-activation. Finally, we demonstrate the potential of improved concept prediction models for (re-)discovering diagnostic and survival-associated biomarkers. We make our benchmark available at: \url{https://github.com/microsoft/HistoConceptBench}.
\end{abstract}

\section{Introduction}

Machine learning models have shown impressive capabilities at predicting difficult targets from whole-slide histopathology images, including molecular alterations \cite{kather2020pan, echle2021biomarkers, lazard2022hrd, vorontsov2023virchow, arslan2024systematic, campanella2025real}, patient survival risk \citep{saillardPredictingSurvivalHepatocellular2020, skrede2020outcome, chenPancancerIntegrativeHistologygenomic2022a, vorontsov2026prism2}, and treatment response \cite{vaidya2025molecular}. In many cases, these models outperform clinical baselines and (limited) human expert knowledge, suggesting they may have identified unknown connections between histopathological patterns and the prediction target. Exposing these connections and making them understandable to experts could lead to the discovery of novel histological biomarkers, which could inform better clinical decision rules or even hypotheses about targetable biological mechanisms.

The challenge of making a model's prediction strategy explicit is frequently approached via interpretability or explainable AI (XAI) techniques. The most common method is computing heatmaps that localize whole-slide image regions the model focuses on, derived from attention weights, post-hoc attribution, or inherently interpretable model architectures \cite{ilse2018attentionmil, lu2021clam, shao2021transmil, chenPancancerIntegrativeHistologygenomic2022a, lee2022derivation, javed2022additivemil, early2022shapmil, hense2024xmil, bouzid2024barretts, jamshidiidajiAttentionHeatmapsHow2026}. An alternative is to connect slide-level predictions to visual prototypes, i.e., groups of morphologically consistent image patches \cite{rymarczyk2022protomil, vu2023h2t, song2024prototyping}.
Recent works further employ sparse autoencoders to isolate prediction-relevant latent features, which are then visualized via image patches that activate these features the most \cite{le2024sae, sun2025protomil, picasso2026, bisson2026sarcoma, redlich2026gbm, meissen2026automatic}. All of these approaches yield representative image patches for interpretation. Yet, to make the model strategy understandable to experts, and to derive testable hypotheses about potential biomarkers, such visual information still needs to be translated into \textit{human-interpretable} histological descriptions.

We argue that this translation is an important task that necessitates deeper attention.
The most established approach is manual interpretation by pathologists via visual inspection \cite{kather2020pan, saillardPredictingSurvivalHepatocellular2020, chenPancancerIntegrativeHistologygenomic2022a, vorontsov2026prism2, lee2022derivation, javed2022additivemil, hense2024xmil, jamshidiidajiAttentionHeatmapsHow2026, song2024prototyping, sun2025protomil, picasso2026, bisson2026sarcoma, redlich2026gbm}, which is expensive and not scalable. Furthermore, even experts can be subject to biases and errors, and may struggle to handle the complexity of interpreting a large number of potentially diverse representative patches.
Some works characterize relevant patches by computing cell-level features such as counts, interactions, or geometry \cite{diao2021human, simil, markey2025spatial, trost2026agentic}. However, such low-level features do not capture the rich language pathologists have developed to describe tissue properties on various levels, such as subcellular, cytoplasmic, microenvironmental, or architectural features.

An alternative approach is to use a pre-trained CLIP-style vision--language model (VLM) \cite{radford2021clip} in combination with a pathology-specific concept bank to predict which pre-defined concepts are present in any given patch. The concept bank can capture a wide variety of histological features, ranging from low-level subcellular or cytoplasmic properties (e.g., ``chromatin clearing'', ``mucin production'') to high-level architectural descriptions (e.g., ``sheet-like growth'', ``cribriform pattern''). Originally proposed by Sun~et~al.~\cite{conceptmil}, recent work has extended this idea to a large-scale, over-complete histopathology concept bank and shown its potential for discovery \cite{lazard2026ruby}. Importantly, this method is scalable and yields reproducible outcomes.

Despite the apparent advantages of this VLM-based approach, its effectiveness depends on the VLM's ability to accurately predict concept presence. Yet, existing pathology benchmarks for VLMs mostly focus on coarse-grained prediction targets like disease subtyping or tissue segmentation \cite{conch, pathgen2024, quilt1m, musk, zhou2026keep, bareja2026benchmark}. To the best of our knowledge, multi-level concept prediction capabilities have not been systematically investigated. To address this shortcoming, this work focuses on evaluating and improving concept prediction models for histopathological discovery. We make the following contributions:
\begin{itemize}[leftmargin=9pt, nosep]
    \item 
    \textbf{Benchmark}: We construct benchmark datasets to assess models on 278 pathological concepts across four tissue types and propose three complementary evaluation metrics. (Sec.~\ref{sec:benchmark})
    \item 
    \textbf{Evaluation}: We evaluate three pathology VLMs and identify structural co-activations as a major barrier to effective discovery. (Sec.~\ref{sec:evaluation})
    \item 
    \textbf{Improvement}: We empirically compare three improvement strategies for concept prediction models: sparsification, ensembling, and finetuning. We observe that combining finetuning with sparsification enhances concept predictability at low co-activation levels. (Sec.~\ref{sec:improvement})
    \item 
    \textbf{Discovery}: We showcase the potential of concept prediction models to identify diagnosis- and survival-relevant histomorphological markers in three discovery settings. (Sec.~\ref{sec:application})
\end{itemize}

\section{Preliminaries: concept prediction with VLMs}
\label{sec:preliminaries}

In this section, we describe how we predict concepts from pathology images using VLMs and a large-scale pathology-specific concept bank. Throughout this work, we use a concept bank that was extracted by Lazard~et~al.~\cite{lazard2026ruby}. It contains 989 pathological concepts extracted from the captions of the QUILT-1M dataset \cite{quilt1m}. The concepts cover various levels of granularity, such as nuclear, cytoplasmic, cellular, cell interaction, stromal, and architectural features.

Let $C=\{ c_{1}, \ldots, c_{K} \}$ be the \textit{concept bank}. We call $h: \mathbb{R}^{d_{\text{img}}} \rightarrow \mathbb{R}^{K}$ a \textit{concept prediction model}: for a given patch image $x$, it predicts an \textit{activation score} $h(x)_{i}$ for each concept $c_{i} \in C$. The higher $h(x)_{i}$, the stronger the evidence for the presence of concept $c_{i}$ in $x$. We obtain a zero-shot concept prediction model from a CLIP-style VLM by computing the cosine similarities between the patch embedding $f(x)$ and the text embeddings $g(c_{i})$ of the concept bank atoms $c_i \in C$.

We assume that in a discovery setting, we have two sets of patches representing classes of interest (e.g., subtype A vs.\ B, low-risk vs.\ high-risk, treatment response vs.\ no response). We call this a \textit{contrastive dataset} $\mathcal{D} = \{ \{ x^{A}_{1}, \ldots, x^{A}_{N} \}, \{ x^{B}_{N+1}, \ldots, x^{B}_{2N} \} \}$. We want to identify which concepts best explain the difference between the two sets. To do this, we obtain patch-level activation scores for each concept using a concept prediction model. The extent to which the activation scores of a concept can distinguish the two sets of tiles is measured via the AUROC, which we use to identify the most relevant concepts. In the following, we refer to this AUROC as the \textit{concept prediction score} $\hat{y}_{i}(\mathcal{D})$ for concept $c_{i} \in C$. A discussion of our concept prediction approach is provided in App.~\ref{apx:modeling}.

\section{HistoConceptBench: a benchmark for concept prediction models}
\label{sec:benchmark}

\subsection{Concept labeling pipeline}
\label{sec:concept_labeling}

To evaluate and improve concept prediction models, we obtain a dataset with extensive concept label annotations. For this, we compose a pipeline to automatically match the concepts of the QUILT-1M concept bank \cite{quilt1m, lazard2026ruby} to the captions of an image--caption dataset using NLP and LLMs.
Specifically, we use the PathGen dataset \cite{pathgen2024}, which contains 1.6 million patches from TCGA with LLM-generated histological captions. Our pipeline consists of the following steps (details in App.~\ref{apx:labeling_details}):
\begin{enumerate}[leftmargin=9pt, nosep]
    \item 
    \textbf{Concept equivalence sets}: We de-duplicate the concept bank to subsets of concepts $\bar{C}_1 \ldots, \bar{C}_{K'} \subset C$ with approximately equivalent semantics. This results in a partitioning of the $K=989$ concepts into $K'=605$ equivalence sets (we refer to these sets as \textit{concept groups}).
    \item 
    \textbf{Concept--caption matching}: We extract noun-phrase atoms from all PathGen captions and drop negated atoms (e.g., ``no evidence of \{atom\}''). We then match the concept groups to the PathGen atoms, resulting in $20.3$ concepts per caption on average (Fig.~\ref{fig:pipeline}b).
\end{enumerate}

We further compute a patient-level split of the PathGen samples, reserving 30\% of the patients for concept benchmarking and 70\% for concept model improvement.

\subsection{Benchmark data and metrics}

\begin{figure}[t]
    \centering
    \includegraphics[width=1.0\linewidth]{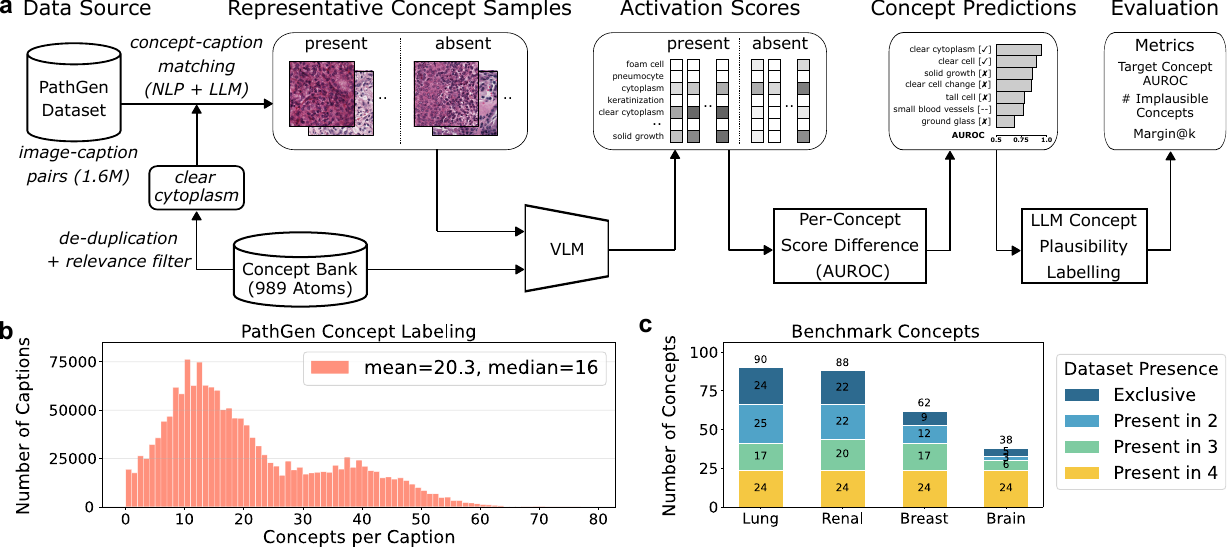}
    \caption{\textbf{Overview of the concept labeling and benchmark creation}. \textbf{a}~Benchmark dataset creation process. We process the captions of the PathGen dataset via a multi-stage NLP pipeline to identify representative concept patches for a large number of concepts from our concept bank. For benchmarking, we evaluate how well a VLM recovers the correct concept through its predictions. \textbf{b}~Concept labeling statistics of the PathGen captions after applying our NLP pipeline. \textbf{c}~Numbers of concept groups evaluated in our four tissue-specific benchmark datasets (lung, renal, breast, brain). Some concept groups are evaluated across multiple tissue types, while others are exclusively represented in one tissue type.}
    \label{fig:pipeline}
\end{figure}

Building on the concept-labeled PathGen dataset, we construct \textbf{HistoConceptBench}, a novel benchmark to measure whether models can identify selected pathological concepts (overview in Fig.~\ref{fig:pipeline}a, details in App.~\ref{apx:benchmark_details}).

First, we select four tissue types accounting for diversity and data availability: lung, renal, breast, and brain. For each tissue type, we pick concept groups for which at least 200 representative patches are available. We exclude concept groups that an LLM deems irrelevant or too generic in the context of the respective tissue type, e.g., ``nucleus'' or ``stroma''. Per evaluated concept group $\bar{C}_{\text{eval}}$, we randomly sample 200 patches in which the concept is labeled present (positive samples) and 200 patches in which the concept is labeled absent (negative samples), forming a contrastive dataset $\mathcal{D}_{\text{eval}}$. Although any of these patches may carry a range of different concepts, the key difference between the two patch sets should be the concepts from $\bar{C}_{\text{eval}}$, which a well-performing concept prediction model should be able to identify. In total, we extracted 83,877 patches to evaluate 278 concepts across the four tissue types (Fig.~\ref{fig:pipeline}c).

Per evaluated concept group $\bar{C}_{\text{eval}}$, we compute the concept prediction scores $\hat{y}_i(\mathcal{D}_{\text{eval}})$ for each concept $c_i \in C$ using a VLM. To assess the quality of these predictions, we label the predicted concepts as either \textit{correct}, \textit{plausible}, or \textit{implausible}. A correct concept is any concept from $\bar{C}_{\text{eval}}$. A plausible concept is a distinct concept that is expected to almost always co-occur with the correct concepts ($c_{i}$ present $\Leftrightarrow$ $c_{j}$ present) due to an underlying biological connection according to an LLM (details in App.~\ref{apx:benchmark_details}). All other concepts are deemed implausible. Using this labeling and the concept prediction scores, we define three metrics that we compute per evaluated concept group $\bar{C}_{\text{eval}}$:
\begin{itemize}[leftmargin=9pt,nosep]
    \item 
    \textbf{Target Concept AUROC}: The highest AUROC $\hat{y}_{i}(\mathcal{D}_{\text{eval}})$ of any correct concept $c_{i} \in \bar{C}_{\text{eval}}$ (optimal:~$1.0$). It represents the potential of the model to recognize concept presence ``in isolation'', i.e., when only using the correct text prompts instead of the whole concept bank.
    \item 
    \textbf{Number of Implausible Concepts}: The number of implausible concepts with an AUROC ${\hat{y}_{i}(\mathcal{D}_{\text{eval}}) > 0.65}$ (optimal:~$0$). It quantifies the overall noise level of the model's predictions.
    \item 
    \textbf{Margin@10}: The difference between the Target Concept AUROC and the mean of the AUROC of the top-10 highest-scoring implausible concepts (optimal:~$1.0-0.5=0.5$). It measures how well a correct concept can be recovered when using the full concept bank.
\end{itemize}

\subsection{Discussion of the benchmark design}
\label{sec:benchmark_discussion}

\textbf{Label noise.} Since our LLM- and caption-based concept labeling is imperfect, we anticipate label noise in both positive and negative samples, which may vary across concept groups. However, the contrastive dataset design makes the benchmark relatively robust to label noise. Specifically, note that a good concept prediction model will score significantly better than random in Target Concept AUROC and Margin@10 even under medium to high noise levels (see App.~\ref{apx:benchmark_label_noise_discussion} for details).

\textbf{Plausibility labeling.} Our definition of plausibility is quite strict, as it does not account for correlated or even causally related concepts that do not ``almost always'' co-occur. The motivation is that in a discovery setting, we argue a concept prediction model needs to be able to identify the ``correct'' or truly predictive concept and to separate it from correlated or even causally related concepts that are not equivalent and therefore not fully predictive.

\textbf{Metric definitions.} For the Number of Implausible Concepts, we choose the threshold $0.65$ to only capture implausible concepts with a concept prediction score that is significantly greater than what a random activation score distribution would yield (see App.~\ref{apx:benchmark_label_noise_discussion} for a simulation). For the Margin@k metric, we choose the number of compared implausible concepts ($k=10$) greater than 1 for robustness to outliers or mislabeled concepts (e.g., an actually plausible concept that was labeled implausible). At the same time, we keep $k$ low since we anticipate that only the top-predicted concepts matter for interpretation. We note that other hyper-parameter choices for these metrics may also be reasonable.

\section{Evaluating concept prediction models}
\label{sec:evaluation}

\begin{figure}[t]
    \centering
    \includegraphics[width=1.0\linewidth]{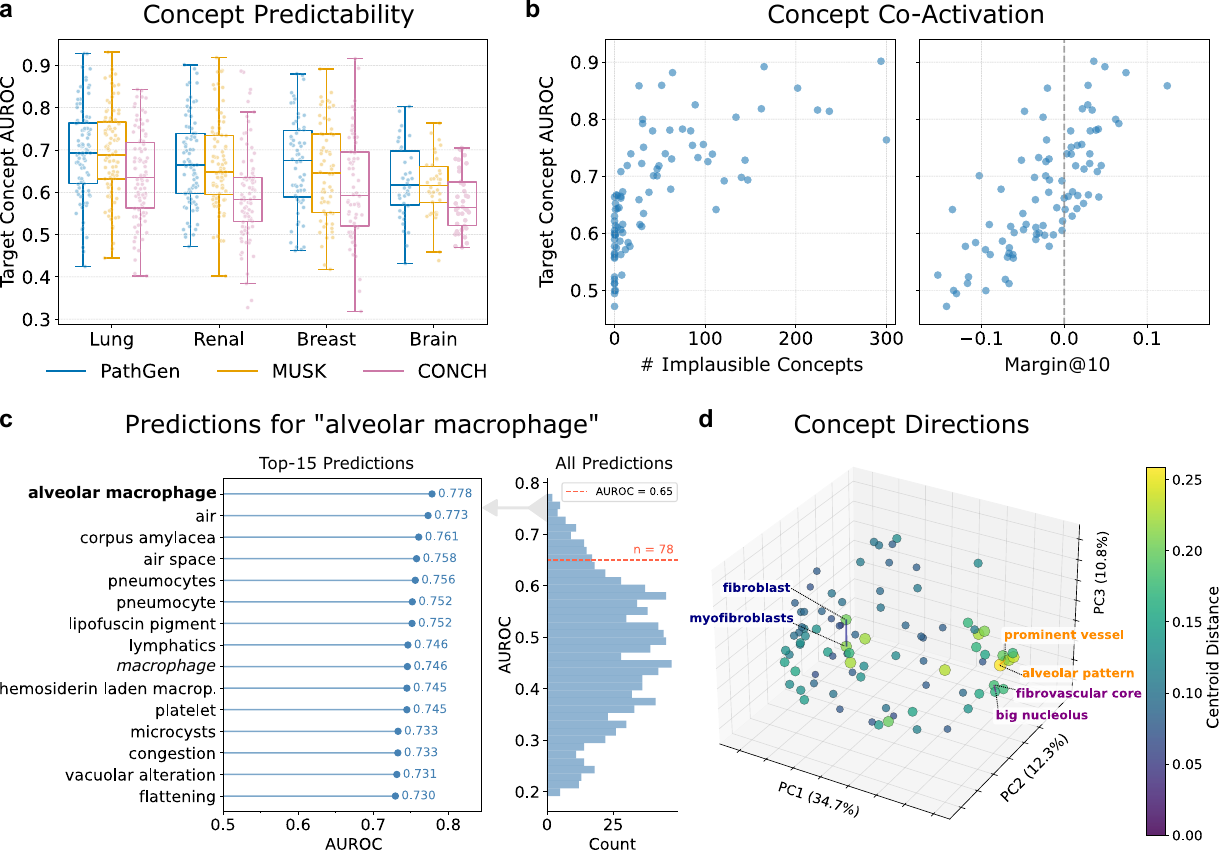}
    \caption{\textbf{Benchmark concept predictability and co-activation patterns}. \textbf{a}~Target Concept AUROC for all evaluated concepts across models and datasets (\textit{higher = better}). \textbf{b}~Co-activation metrics for the PathGen-CLIP-L on the renal benchmark (\textit{lower \# Implausible Concepts = better}; \textit{higher Margin@10 = better}). \textbf{c}~Example concept predictions of the PathGen-CLIP-L model for the benchmark images for the concept ``alveolar macrophage'' in lung tissue (\textbf{bold} = correct; \textit{italic} = LLM-labeled as plausible). \textbf{d}~Visualization of the PCA-reduced image embedding space concept directions (difference between centroids of images with concept present vs.\ absent) and centroid distances, i.e., the length of the concept direction vectors (PathGen model, renal dataset).}
    \label{fig:performance}
\end{figure}

Our new benchmark enables us to systematically assess the concept prediction capabilities of VLMs.
Specifically, we evaluate PathGen-CLIP-L \cite{pathgen2024}, MUSK \cite{musk} and CONCH (V1) \cite{conch}.

\textbf{Concept predictability.}
Figure~\ref{fig:performance}a shows that many concepts are predictable ``in isolation'' with a Target Concept AUROC considerably higher than random. Yet, there is a consistently wide spread with AUROCs ranging from $0.5$ (concept not recovered) to $>0.8$ (highly predictable). Concepts in brain tissue appear generally harder to identify than in lung, renal, and breast tissue. Furthermore, the average Target Concept AUROCs of PathGen-CLIP-L and MUSK were much higher than those of CONCH. However, we note that PathGen-CLIP-L and MUSK have seen TCGA patches during pre-training, and the text encoder of PathGen-CLIP-L has been used in the concept labeling pipeline, which makes fair comparisons between the VLMs difficult. A comprehensive overview of which concepts can be predicted by which model is provided in App.~\ref{apx:benchmark_results}, Figs.~\ref{fig:allconcepts_lung}-\ref{fig:allconcepts_brain}.

\textbf{Concept co-activation.}
Next, we analyze the other two metrics. As an example, we first consider the PathGen model on the renal dataset. Fig.~\ref{fig:performance}b shows that concepts that PathGen predicts more reliably (higher Target Concept AUROC) tend to result in more ``co-activated'' implausible concepts; often more than 50. For many concepts, the prediction scores for correct concepts are not higher than those for the top-10 implausible ones (Margin@10 $<$ 0). Consequently, although many concepts can be predicted in isolation, they are no longer uniquely identifiable against the full concept bank, as many incorrect concepts receive higher or similar prediction scores. We observe this co-activation issue across models and datasets (see App.~\ref{apx:benchmark_results}, Fig.~\ref{fig:coactivation_all}).

\textbf{Examples of co-activation.}
To better understand what types of concepts co-activate, we inspect the concept prediction scores of the PathGen model for a selected lung tissue concept (Fig.~\ref{fig:performance}c). The correct concept (``alveolar macrophage'') received the highest AUROC of $0.78$. However, various other concepts were assigned similarly high prediction scores ($78$ concepts with AUROC $> 0.65$).
Among the highest-scoring concepts, we observe different error categories:
(i) concepts that are hierarchically related to alveolar macrophages (``lipofuscin pigment'', ``macrophage''), (ii) separate concepts that are expected to be moderately correlated with alveolar macrophages due to frequent co-location (``air'', ``pneumocyte''), (iii) and rather unrelated concepts (``platelets'', ``lymphatics''). We emphasize that in all cases, the high prediction scores are surprising, as none of these concepts are strongly correlated with or defining for the presence of alveolar macrophages ($c_{i}$~present~$\Leftrightarrow$~``alveolar~macrophage''~present; detailed analysis in App.~\ref{apx:benchmark_interp}).

\textbf{Image embedding space organization.}
To investigate the causes of co-activation, we analyzed how the concepts are encoded in the image embedding spaces. For each concept in our benchmark datasets, we compute a concept direction vector in image embedding space as the difference between the centroids of the positive and negative concept samples, as commonly done in the context of model steering \cite{rimsky2024steering, wu25axbench}. Strikingly, the concept directions are encoded in a low-dimensional manifold: their participation ratio \cite{gao2017pr} was below 6 for all models and datasets (see App.~\ref{apx:benchmark_results}, Fig.~\ref{fig:effective_dimensionality}). This indicates that the visual concepts are encoded in superposition \cite{elhage2022superposition}, i.e., most are not orthogonal to each other.
Some of the concepts encoded in similar directions (visualized in Fig.~\ref{fig:performance}d) are also semantically similar (e.g., ``fibroblast'', ``myofibroblasts''; $\text{cos\_sim}=0.86$), while others are different concepts that may co-occur only partly (e.g., ``prominent vessel'', ``alveolar pattern''; $\text{cos\_sim}=0.93$). There are also examples of completely unrelated concepts with similar concept directions (e.g., ``fibrovascular core'', ``big nucleolus''; $\text{cos\_sim}=0.86$). We further observe that the similarity between pairs of concept vectors and the concept separability in image space (measured by the length of the concept direction vector) are moderately to strongly correlated with co-activation (see App.~\ref{apx:benchmark_results}, Fig.~\ref{fig:coactivation_correlations}).

Our analyses show that using pathology VLMs with a large, over-complete concept bank results in structural co-activation patterns.
We highlight that this limits the effectiveness of such a VLM in a real-world discovery setting, as its predictions are not trustworthy. Specifically, the VLM will likely predict a large number of concepts with comparably high prediction scores, of which only one (or a few) describe the real morphological biomarker. This makes it impossible to identify the correct concept(s) without further analysis.

\section{Improving concept prediction models}
\label{sec:improvement}

In this section, we explore some approaches for improving concept prediction models. Building on our benchmark results of the previous section, we aim to (i) increase concept predictability (maximize Target Concept AUROC) and simultaneously (ii) reduce co-activation (minimize Number of Implausible Concepts and maximize Margin@10).

\subsection{Methods for model improvement}

We evaluate three approaches (implementation details in App.~\ref{apx:improvement_details}):
\begin{itemize}[leftmargin=9pt, nosep]
    \item 
    \textbf{Sparsification}: Instead of scoring all concepts in the concept bank, we force the model to select a small number of concepts that best describe the image.
    Specifically, we express the image embedding as a sparse linear combination of concept embeddings using SpLiCE \cite{splice, lazard2026ruby}.
    \item 
    \textbf{Ensembling}: Although all evaluated VLMs suffer from co-activations, the affected concepts may differ across models. Therefore, ensembling the predictions of various models may help to cancel out their errors. Given $M$ VLMs, we compute the mean of their concept prediction scores.
    \item 
    \textbf{Finetuning}: We finetune the image encoder of the VLM to make the concept representations more separable and reduce superposition (see Sec.~\ref{sec:evaluation}). For this, we sample up to 200 representative samples per concept group from the training split of the concept-labeled PathGen dataset (see Sec.~\ref{sec:concept_labeling}). We add a multi-label classification head on top of the image encoder that predicts binary concept presence for each concept with available training samples. The prediction head is initialized with text embedding vectors of the respective concepts. We use a weighted BCE loss to propagate information about both concept presence and absence. Since we do not have a large amount of finetuning data for all concepts in the concept bank (including 27 concepts without representative images), we also adopt robust finetuning techniques to maintain the image-text geometry and zero-shot prediction capabilities. Specifically, we compare WiSE-FT \cite{wortsman2022wiseft}, Lipsum-FT \cite{nam2024lipsum}, and keeping the prediction head frozen at the concept text embeddings.
\end{itemize}

\subsection{Results}

\begin{figure}[t]
    \centering
    \includegraphics[width=0.85\linewidth]{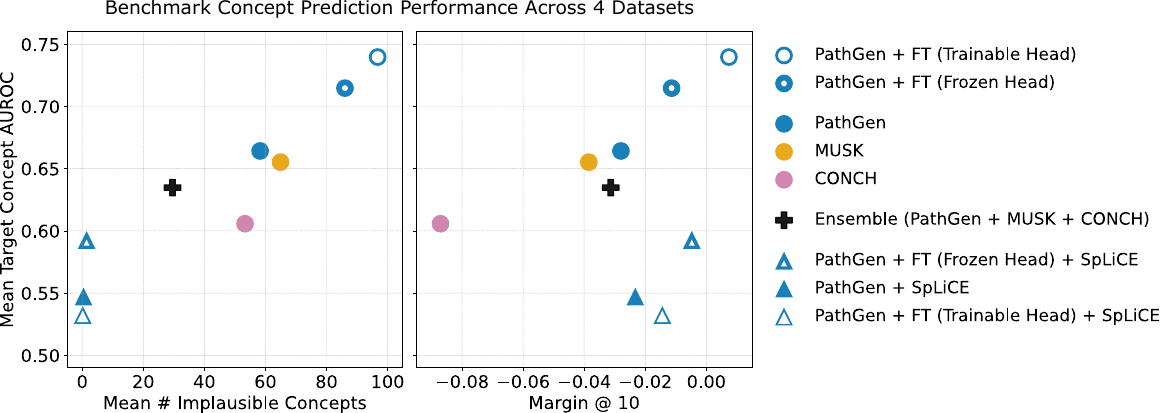}
    \caption{\textbf{Benchmark performance of improved concept prediction models}. We evaluate (i) sparsification through SpLiCE \cite{splice, lazard2026ruby}, (ii) mean-ensembling of CONCH, MUSK, and PathGen, and (iii) the best-performing finetuned PathGen checkpoints with frozen and trainable concept prediction heads. We measure the Target Concept AUROC (\textit{higher = better}) as well as co-activation in terms of Number of Implausible Concepts (\textit{lower = better}) and Margin @ 10 (\textit{higher = better}).
    }
    \label{fig:improvement}
\end{figure}

Fig.~\ref{fig:improvement} shows averaged benchmark results of the best-performing methods. For sparsification and finetuning, we only present results on PathGen-CLIP-L as a representative model with a high base performance. The full numerical results together with bootstrapped confidence intervals are provided in App.~\ref{apx:full_results_error_margins}.

\textbf{Sparsification.}
Confirming previous observations \cite{lazard2026ruby}, sparsification through SpLiCE almost completely eliminates implausible predicted concepts (PathGen: $-99.3\%$ mean Number of Implausible Concepts), but damages concept predictability (PathGen: $-17.6\%$ mean Target Concept AUROC). Practically, this means that fewer concepts can be predicted in isolation, but those that can are distinguishable from implausible concepts.

\textbf{Ensembling.}
We observe that the different VLMs indeed have diverging co-activation patterns and therefore make different mistakes (see App.~\ref{apx:ensembling_results}, Fig.~\ref{fig:ensembling}). Consequently, ensembling indeed results in a reduction of co-activation but does not fully eliminate it, indicating that either more (diverse) VLMs are needed or that some co-activation patterns are fundamentally shared across models. We further note that both concept predictability and margin between correct and incorrect predictions seem to be influenced considerably by the worst-performing models.

\textbf{Finetuning.}
During hyper-parameter optimization, we observe that substantial improvements in concept prediction performance can be achieved while maintaining the zero-shot capabilities of the VLM (see App.~\ref{apx:finetuning_results}, Fig.~\ref{fig:finetuning}). When evaluating two of the best-performing checkpoints (one with trainable head, one with frozen head), we observe consistently improved concept predictability across all concepts and margins between correct and incorrect predictions ($+11.4\%$ Target Concept AUROC for the trainable head; also see App.~\ref{apx:benchmark_results}, Figs.~\ref{fig:allconcepts_lung}-\ref{fig:allconcepts_brain}), with the trainable head model outperforming the frozen head model. However, the Number of Implausible Concepts also increases ($+66.1\%$ for the trainable head), suggesting that the concept superposition in the image embedding space persists.

\textbf{Finetuning + sparsification.}
Finally, we assess whether the finetuned checkpoints benefit from sparsification. Applying SpLiCE to the frozen-head model results in improved concept predictability ($+8.3\%$ Target Concept AUROC compared to PathGen + SpLiCE) at low co-activation. However, the checkpoint with the trainable head did not show improvement. This suggests that the sparse decomposition of SpLiCE breaks down if the image-text geometry is excessively modified.

Overall, we observe a trade-off between concept predictability and co-activation. Combining finetuning (concept predictability gains) and sparsification (co-activation reduction) allows us to escape this trade-off to some degree.

\section{Application of concept prediction models for discovery}
\label{sec:application}

\begin{figure}[t]
    \centering
    \includegraphics[width=1.0\linewidth]{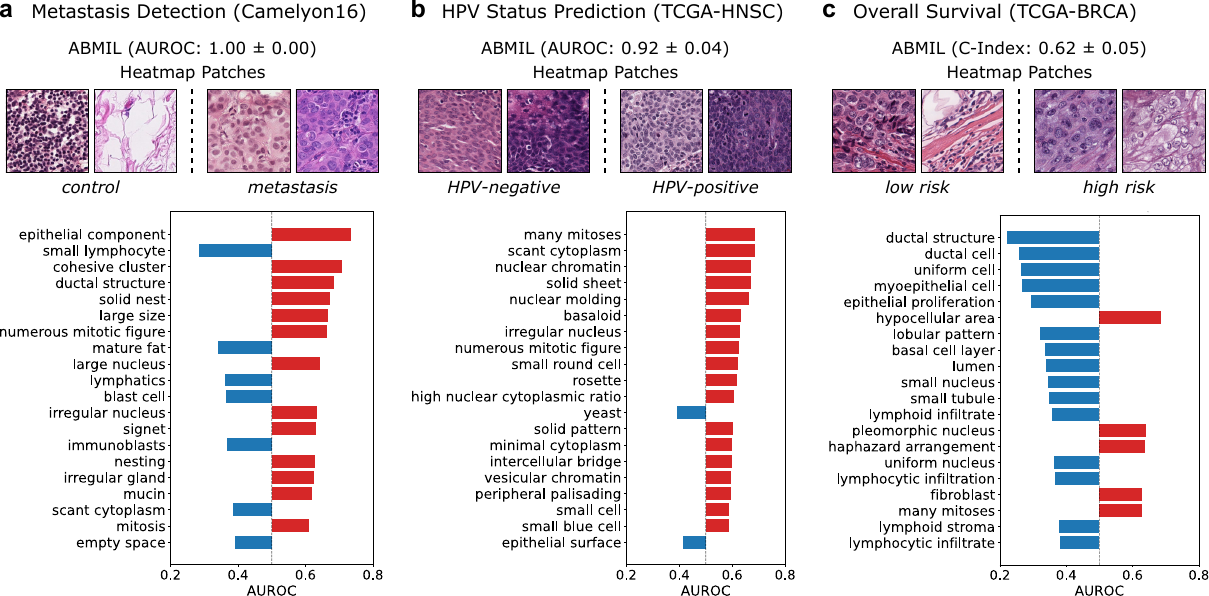}
    \caption{\textbf{Concept predictions for MIL model heatmaps.} We apply the ``PathGen + FT (Frozen Head) + SpLiCE'' model to the most relevant ``Single'' heatmap patches of ABMIL models for tumor detection~(\textbf{a}), biomarker prediction~(\textbf{b}), and survival prognosis~(\textbf{c}). We display the 20 highest-scoring concept predictions per dataset (LLM-based evaluation in App.~\ref{apx:discovery_results}).}
    \label{fig:application}
\end{figure}

In this section, we showcase how concept prediction models can be applied in discovery settings and what types of insights they can yield.
Specifically, we identify morphologies predictive of clinical endpoints using only the heatmaps of trained slide-level models.

\subsection{Experimental setup}

We adopt trained Attention-Based Multiple Instance Learning (ABMIL) models \cite{ilse2018attentionmil} from previous work \cite{jamshidiidajiAttentionHeatmapsHow2026} and consider three tasks:
\begin{itemize}[leftmargin=9pt, nosep]
    \item 
    \textbf{Metastasis detection in breast lymph nodes (Camelyon16)}. MIL models excel at this task, and the underlying morphological patterns of metastases are well-known \cite{bejnordi2017camelyon}.
    \item 
    \textbf{HPV prediction in head and neck squamous cell carcinoma (TCGA-HNSC)}. Human papillomavirus (HPV) infection is an important marker for prognosis and treatment of HNSC \cite{campbell2018tcgascc}. While some morphologies are associated with HPV-positivity or negativity, there are no established rules for diagnosing HPV status from histology alone.
    \item 
    \textbf{Overall survival prediction in breast cancer (TCGA-BRCA)}. End-to-end survival prediction from WSIs is generally a difficult task, where known morphologies are frequently limited to patterns relevant to disease grading, which may have only moderate correlation with patient survival.
\end{itemize}

While Camelyon16 serves as a validation for whether we can recover known morphologies from MIL model heatmaps, the other tasks represent challenging, exploratory settings where models may uncover previously unknown associations between histology and the prediction target.

For each task, we compile a contrastive dataset $\mathcal{D}$ from ``Single'' patch perturbation heatmaps, which have proven particularly faithful to the model prediction \cite{early2022shapmil, jamshidiidajiAttentionHeatmapsHow2026}. Specifically, we extract $k=10$ patches with the highest heatmap scores from the $n=40$ correctly predicted slides with the highest MIL model prediction scores, and compare them to $k=10$ randomly sampled patches from the same slides (Camelyon16) or the $k=10$ lowest-scoring patches from the $n=40$ correctly predicted slides with the lowest MIL model prediction scores (TCGA-HNSC, TCGA-BRCA). To obtain the concept prediction scores $\hat{y}_i(\mathcal{D})$, we apply three methods that performed well on our benchmark: ``PathGen + FT (Trainable Head)'', ``PathGen + FT (Frozen Head) + SpLiCE'', and ``Ensemble''. To get an impression of how reasonable the predictions are in the context of the respective task, we use an LLM to assess the plausibility of the top-30 ranked concepts per model. Further details are provided in App.~\ref{apx:discovery_details}.

\subsection{Results}

We observe that the sparsified ``PathGen + FT (Frozen Head) + SpLiCE'' model yields the largest number of reasonable predictions across the three datasets according to the LLM judge (see App.~\ref{apx:discovery_results}). This suggests that the reduction of co-activation is essential for applying concept prediction models in discovery settings.
The top-20 predictions of the ``PathGen + FT (Frozen Head) + SpLiCE'' model are presented in (Fig.~\ref{fig:application}a-c), which we selected for review by a pathologist.

The concept prediction model outputs known morphologies that metastatic breast cancer cells take in lymph node tissue (``epithelial component'', ``cohesive cluster'', ``solid nest'') as well as concepts specific to tumor subtypes (``ductal structure'', ``signet''). It also identifies known markers of HPV-positive head and neck tumors, including the basaloid phenotype (``basaloid'', ``scant cytoplasm'') and elevated proliferation (``many mitoses''). For breast cancer survival, it recovers the three components of the Nottingham histologic grade \citep{rakha2008prognostic}: nuclear grade (``small nucleus'' vs.\ ``pleomorphic nucleus''), mitotic count (``many mitoses''), and tubule/gland formation (``small tubule'' vs.\ ``haphazard arrangement''), which is encouraging given that grade is one of the few validated histology-based prognostic markers in breast cancer (more detailed analyses in App.~\ref{apx:discovery_interpretation}).

In addition, the model also produced some unexpected concept predictions. ``Nuclear molding'' and ``rosette'' are terms that are more established in neuroendocrine morphology than in HPV-positive head and neck tumors, while ``yeast'' has no known direct connection to HPV-negativity (Fig.~\ref{fig:application}b). ``Epithelial proliferation'' is predicted as a low-risk breast cancer morphology, though all breast carcinomas are epithelial proliferations regardless of subtype or grade, and ``hypocellular area'' is not an established high-grade marker (Fig.~\ref{fig:application}c).
We note that these concepts are particularly interesting: while they could be the result of shortcuts learned by the ABMIL models or artifacts in the concept prediction model such as co-activation, they may also point to genuine connections in the data that were not previously known.

Our proof-of-concept analysis shows that the finetuned and sparsified concept model can translate MIL model heatmaps into pathological concepts connected to the actual prediction targets. This may enable hypothesis generation about unknown connections between morphologies and endpoints.

\section{Conclusion}

In this work, we have developed a benchmark to assess the abilities of VLMs to predict histopathological concepts. While many concepts could be predicted with reasonable accuracy in isolation, we found that systematic co-activation patterns bury some of them in noise. We further observed a trade-off between concept predictability and co-activation, and identified finetuning in combination with sparsification as a promising pathway to escape this trade-off. Finally, we showcased how concept prediction models can recover diagnostically and prognostically relevant histological patterns from MIL model heatmaps.

A core limitation of our work is the reliance on LLM-generated captions, NLP-based caption matching, and VLM/LLM assessments in the benchmark creation process. As a consequence, the Target Concept AUROCs for some concepts may be low because of the data quality, irrespective of the capabilities of the VLMs. Furthermore, our metrics may not always be comparable across concept groups due to differences in data quality. However, we argue that the benchmark is still useful. First, the contrastive dataset design yields some robustness to noise (see Sec.~\ref{sec:benchmark_discussion}). Second, the fact that VLMs successfully predict many concepts is evidence for sufficient concept signal in the benchmark data. Third, even if the data quality is insufficient for some concepts, this does not invalidate the other concepts. Regardless, future data validation by pathologists could significantly improve the benchmark.

Furthermore, the concept benchmark is derived from TCGA and PathGen data, and the text encoder of PathGen-CLIP-L is used in the benchmark creation process. This gives the PathGen-CLIP-L and VLMs pretrained on TCGA data an unfair advantage, which also extends to the TCGA-HNSC and TCGA-BRCA cohorts in the proof-of-concept discovery application. However, despite this advantage, we still observe co-activation issues in these models. Nevertheless, the generalization of concept predictions to independent cohorts has yet to be evaluated.

We also highlight that the evaluated improvement methods were just an initial exploration, and there may be many better ways to enhance concept prediction performance. Another interesting future direction is to assess the impact of the concept bank, e.g., how modifying its composition affects the prediction outcomes. Beyond using a fixed concept bank, an intriguing question is how to discover novel relevant histomorphological concepts that are not covered by existing terminology.

Ultimately, we anticipate that concept prediction models could become an important building block for histopathological discovery, e.g., in combination with MIL models or as part of agentic discovery frameworks \cite{vaidya2025nova, trost2026agentic, eich2026lucaid}. We therefore believe that our benchmark and observations can provide useful guidance for the development of future vision--language models with better concept prediction capabilities and inherent sparsity.


\newpage
{
\bibliographystyle{unsrt}  
\bibliography{bibliography}
}


\newpage

\appendix

\section{Declarations}

\subsection{Declaration of LLM usage}

LLMs were used for writing the code and as tools within the pipelines (see below). In the process of writing the paper, we used LLMs to improve grammar and flow, sanity-check pathological interpretations, create and improve visualizations, and verbalize implementation details from the code. We did not use LLMs for creating or modifying references. All LLM generations were carefully checked and corrected, and we take full responsibility for every section of the paper.

\subsection{Acknowledgments}

The results shown here are in part based upon data generated by the TCGA Research Network: \url{https://www.cancer.gov/tcga}.

\section{Supplementary information: concept prediction with VLMs}
\label{apx:modeling}

We highlight that our approach relies on having representative sets of patches to identify relevant concepts. A more strict formulation would require a concept prediction model to predict the binary presence or absence of a concept in a patch, i.e., $h(x)_{i} \in \{ 0, 1 \}$. In this case, we could directly characterize individual patches and would not require such image sets for the activation scores to become meaningful. Yet, our approach comes with multiple advantages. First, we do not need to define binarization thresholds for activation scores, which is practically difficult for zero-shot models. Second, it enables us to surface subtle concepts: although a visually distinct concept like ``procedural hemorrhage'' (bleeding) may generally receive higher activation scores than a subtle concept like ``perineural invasion'' (tumor cells around nerve), the latter may be the one that shows consistent activation differences across groups. Note that this advantage of contrastive sets has also been reported in previous work \cite{bouanani2026contrastive}. Third, contrastive patch sets often naturally emerge in practical discovery settings: heatmaps of slide-level prediction models, prototype-based models, and sparse autoencoders all yield groups of relevant patches \cite{ilse2018attentionmil, shao2021transmil, lu2021clam, javed2022additivemil, hense2024xmil, jamshidiidajiAttentionHeatmapsHow2026, song2024prototyping, sun2025protomil, redlich2026gbm, bisson2026sarcoma, picasso2026}.

\section{Supplementary information: benchmark experiments}
\label{apx:benchmark}

For all LLM operations, we used GPT-5.2 (Azure OpenAI, API version 2024-12-01-preview).

\subsection{Concept labeling pipeline}
\label{apx:labeling_details}

\paragraph{Concept equivalence sets.}

To construct the concept equivalence sets, we begin with the 989 text atoms in the concept bank and encode each one with PathGen-CLIP-L \cite{pathgen2024}. For each anchor atom, we compute the full pairwise cosine-similarity matrix between all atom embeddings, normalize each row by subtracting the median off-diagonal similarity and dividing by $1-\mathrm{median}(\mathrm{off\text{-}diag})$, and retain only candidate atoms with normalized similarity above a threshold of 0.5. Candidates are then evaluated in batches of 50 using a pathology-specific prompt that defines equivalence as either direct synonymy or near-perfect co-occurrence. Each batch is processed with an LLM in randomized candidate order, and the resulting candidate-level assessments are parsed into a symmetric sparse graph. We then enforce transitivity by treating this graph as an undirected network and merging all atoms within each connected component into a single equivalence set, while leaving atoms with no equivalent neighbors as singleton groups. The final output is a disjoint partition of the full 989-atom concept bank into equivalence groups and singleton groups.

\paragraph{Caption atomization.}

Following the concept bank creation in Lazard~et~al.~\cite{lazard2026ruby}, each PathGen caption is first segmented into sentences and converted into affirmed noun-phrase atoms by lowercasing, tokenizing, lemmatizing, POS-tagging, and noun-phrase chunking, with sentence-scoped negation patterns removed so that only asserted visual entities are retained. The negation patterns are a list of LLM-generated phrases (e.g., ``was lacking'', ``no evidence of'', ``no notable''). The resulting atom bank is then lexically filtered by removing LLM-generated implausible terms and generic stoplist entries (e.g., ``tissue'', ``finding'', ``diagnosis''), yielding a cleaned set of atoms.

\paragraph{Concept-caption matching.}

Both the set of caption atoms and the 989 concept-bank atoms are encoded by the text encoder of PathGen-CLIP-L; before L2-normalization, the population mean of the atom and concept embeddings is subtracted to reduce embedding anisotropy. We then match the concept bank captions to the PathGen atoms. Specifically, concept-atom pairs with centered cosine similarity at or above an acceptance threshold of 0.99 are automatically accepted, whereas atoms in the referral band between a lower threshold of 0.8 and the acceptance cutoff are verified by an LLM per concept in batches of fixed prompt capacity using a pathology-specific equivalence prompt, with results parsed into confirmed and rejected atom-concept pairs. The accepted and confirmed assignments are merged, and each atom is expanded to all members of its concept group before final caption assignment, so that an atom matched to one concept propagates to all equivalent concepts in the same connected component. Final labeling is performed by exact matching of each caption atom against this verified, equivalence-expanded atom map, yielding a sparse binary caption-by-concept matrix in which each caption is associated with all matching concept labels.

\subsection{Benchmark dataset creation}
\label{apx:benchmark_details}

\paragraph{Concept selection.}

For each candidate concept group per tissue type, we prompt an LLM to determine whether the concepts in this group are both plausible in that tissue and informative enough to show meaningful variation, rather than a near-universal feature with little differential value. This is repeated three times and the final verdict is the majority vote across repeats. Only concept groups that pass this tissue-specific relevance check are retained as the final evaluation set for that tissue.

\paragraph{Plausibility labeling.}

For each tissue type, we evaluate whether pairs of distinct, tissue-relevant benchmark concepts are strongly biologically correlated within that tissue. Starting from the set of confirmed relevant concept groups for a given tissue, we consider all pairs of those concept groups and prompt an LLM to determine whether the presence of one concept would be expected to co-occur with the other in more than 80\% of randomly sampled patches from that tissue because of a shared underlying biological or pathological process. This criterion is intentionally strict: pairs are considered correlated only when the association is near-deterministic, not merely common, weakly associated, or subtype-restricted. All pairs that are considered correlated are also considered plausible predictions for each other, whereas all other concepts are considered implausible.

\subsection{Robustness to label noise}
\label{apx:benchmark_label_noise_discussion}

In this section, we argue why the contrastive dataset design makes the benchmark robust to considerable levels of label noise.

First, notice that the label noise in the negative samples should generally be bounded by the overall prevalence of the concept in the data of the tissue type, which should be relatively low for most concepts.

Say we have a perfect concept classifier for a concept, i.e., the activation score it assigns to any patch that has the concept is greater than the activation score it assigns to any patch that does not have it. If the contrastive dataset is perfectly labeled, it therefore predicts a concept prediction score of 1.0 (AUROC) for this concept.

Now, assume there is label noise in the contrastive dataset, specifically: a fraction of $err_{neg}$ of the negative samples are mislabeled, and $err_{pos}$ of the positive tiles are mislabeled. Then, note that the expected concept prediction score (AUROC) is $1.0-0.5(err_{neg} + err_{pos})$. For example, if a concept has 10\% labeling noise in the negative samples ($err_{neg}=0.1$, e.g., due to overall prevalence of 10\%), it can have a positive $err_{pos}$ of 50\% and the concept prediction AUROC will still be 0.7.

Now, assume that there are 988 random concept predictors (of 989 concepts in the concept bank), i.e., assigning an activation score sampled independently from a normal distribution $\mathcal{N}(0,1)$ to each sample. Simulating this over 500 repetitions, we found that the mean concept prediction AUROC of the top-1 random predictor on a contrastive dataset with 200 positive and 200 negative samples is $0.593$ (95\% CI: $[0.577, 0.613]$). Therefore, in the above scenario, the correct concept predictor will achieve a considerably higher concept prediction AUROC than all random predictors even under relatively high label noise (say, $err_{neg} + err_{pos} \leq 0.7$). Note that in this case, the Margin@10 is expected to be positive. Furthermore, the Number of Implausible Concepts (with the 0.65 AUROC threshold) is expected to be (close to) 0.

Therefore, we argue that the contrastive dataset design makes the benchmark useful even under significant label noise, as it can still distinguish a good concept prediction model from one that does not recognize a concept.

\subsection{Interpretation of co-activation examples}
\label{apx:benchmark_interp}

Some of the co-activated concepts for ``alveolar macrophage'' in lung tissue (Fig.~\ref{fig:performance}c) are hierarchically related: ``lipofuscin pigment'' (contents), ``macrophage'' (superclass). Although correlations are expected in these cases, such concepts should still receive much lower prediction scores, since super-concepts are expected to also appear in negative samples without alveolar macrophages, while subtype concepts should be present in fewer positive samples. Note that ``macrophage'' was still considered strongly correlated to ``alveolar macrophage'' by the LLM and therefore ``plausible'' in this context. Other predictions are separate, not hierarchically related concepts that are expected to be only moderately correlated to the correct concept (``air'', ``air space'', ``pneumocytes'', ``corpus amylacea'', ``congestion'', ``microcysts'', ``vacuolar alteration'',  `flattening''). Hence, their prediction scores close to the Target Concept AUROC are surprising. Finally, some concepts are at most weakly related: ``platelets'' and ``lymphatics'' typically occur in different tissue compartments than alveolar macrophages, and their co-activation seems to be an artifact.

\subsection{Additional results}
\label{apx:benchmark_results}

\begin{figure}[ht]
    \hspace{15mm}
    \includegraphics[width=0.65\textwidth]{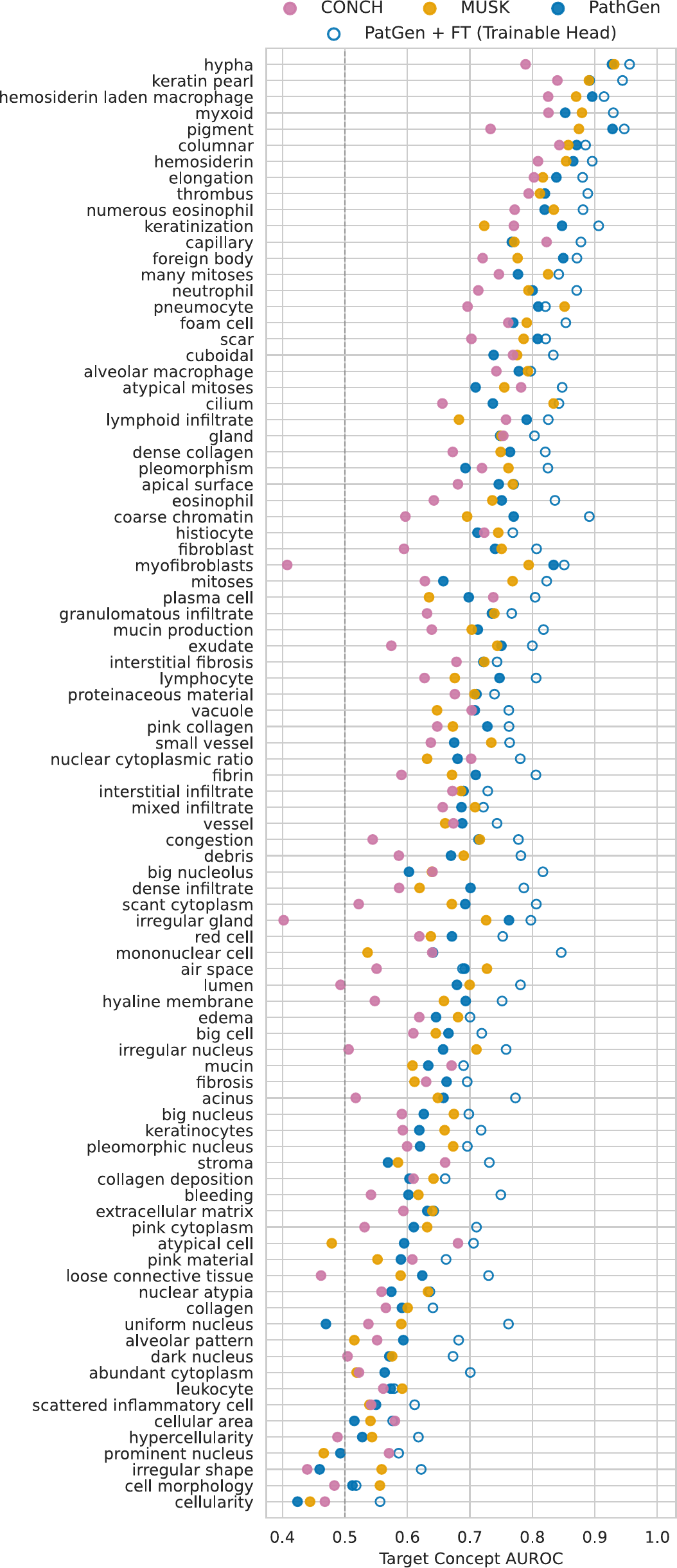}
    \caption{\textbf{Benchmark results for the lung dataset}.}
    \label{fig:allconcepts_lung}
\end{figure}

\begin{figure}[ht]
    \hspace{15mm}
    \includegraphics[width=0.65\textwidth]{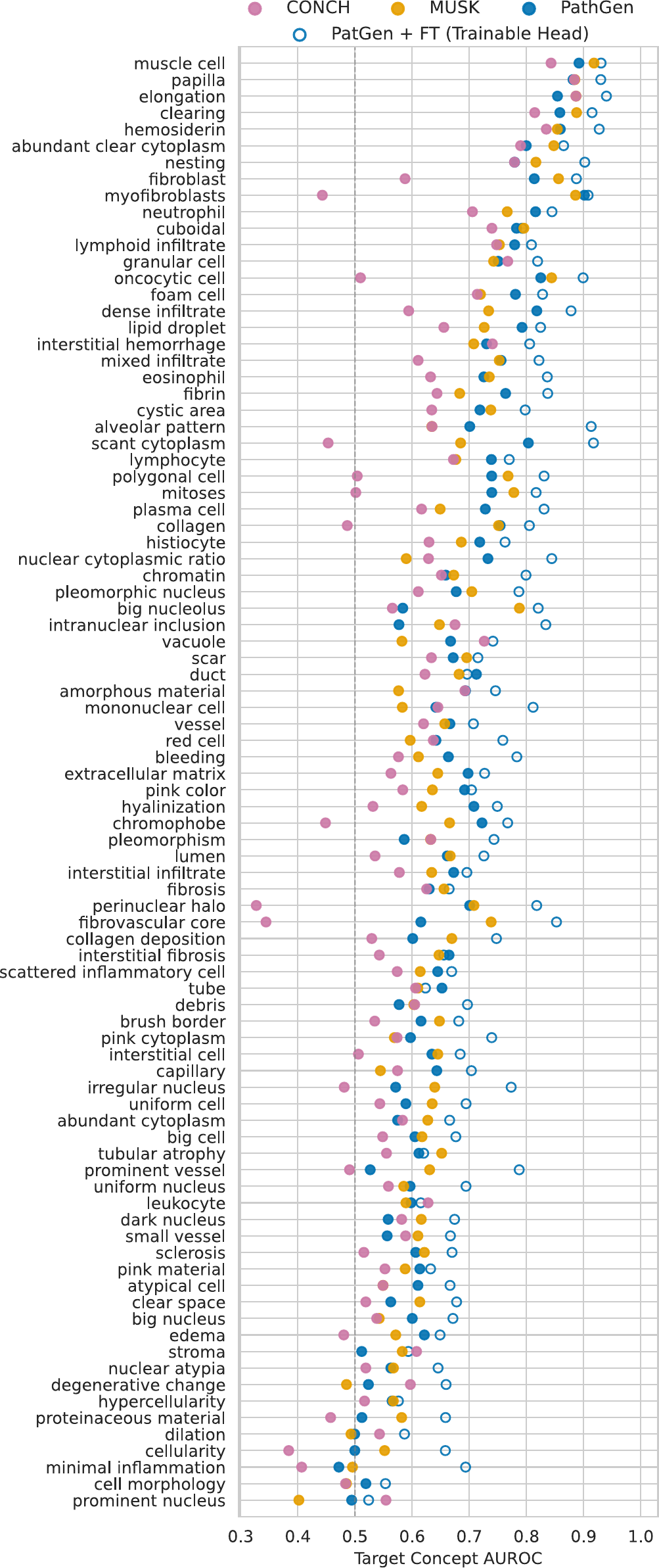}
    \caption{\textbf{Benchmark results for the renal dataset}.}
    \label{fig:allconcepts_renal}
\end{figure}

\begin{figure}[ht]
    \hspace{15mm}
    \includegraphics[width=0.65\textwidth]{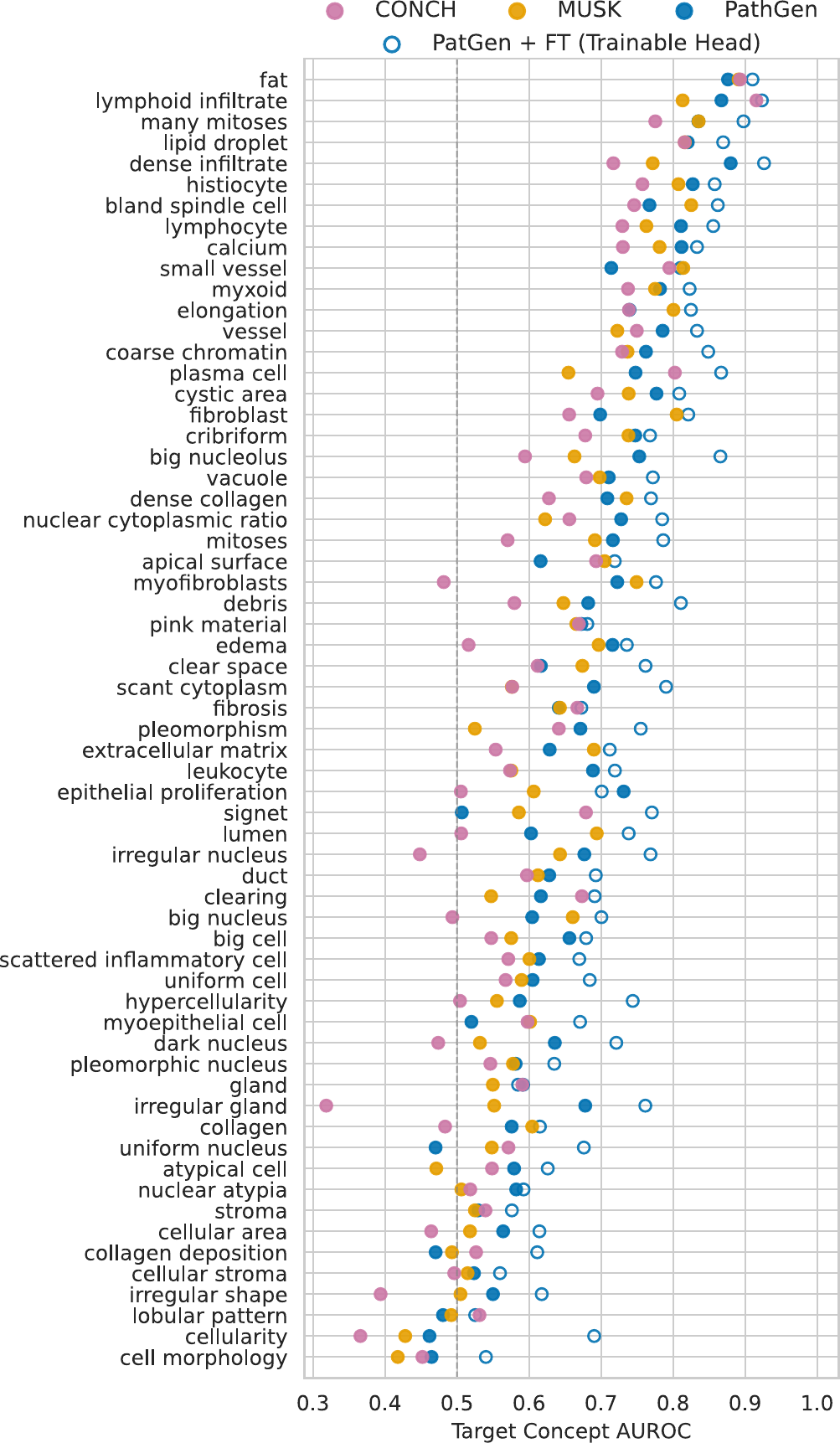}
    \caption{\textbf{Benchmark results for the breast dataset}.}
    \label{fig:allconcepts_breast}
\end{figure}

\begin{figure}[ht]
    \hspace{15mm}
    \includegraphics[width=0.65\textwidth]{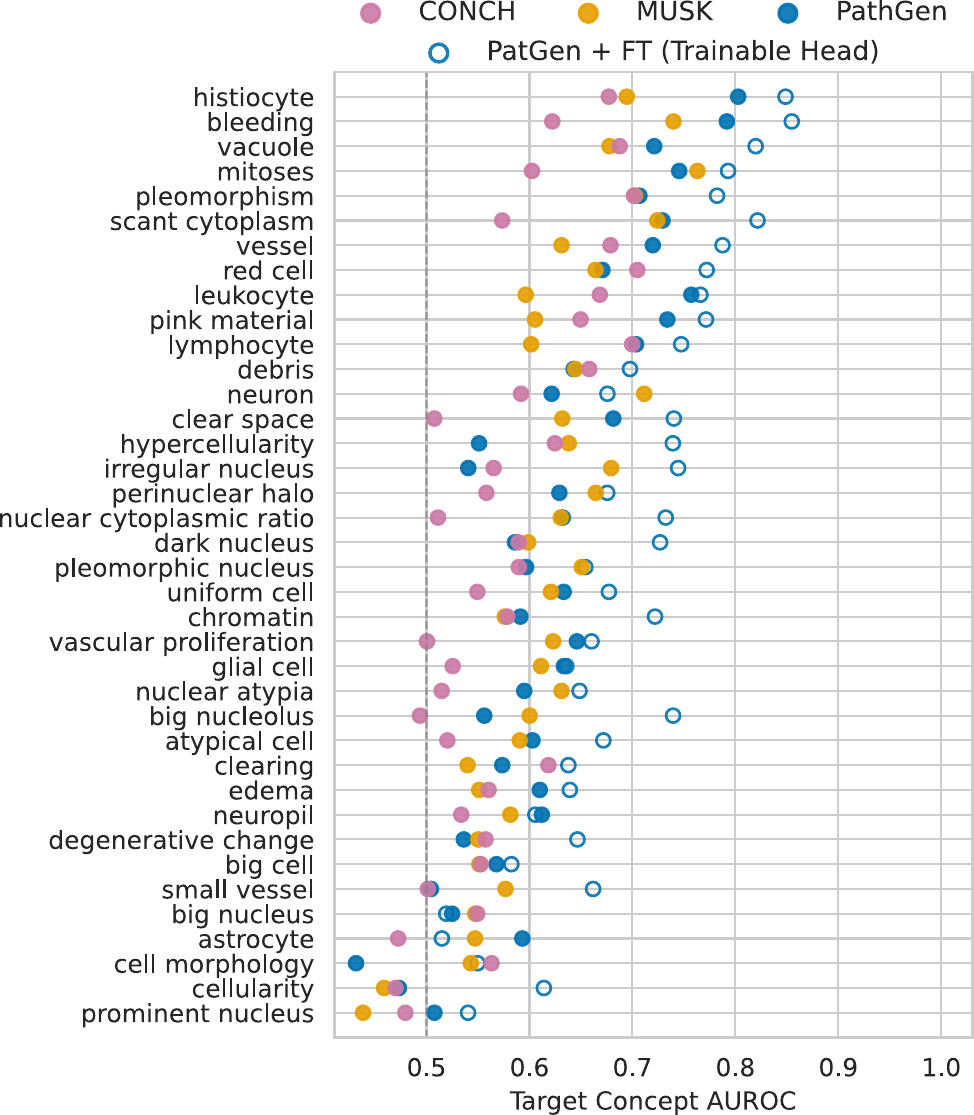}
    \caption{\textbf{Benchmark results for the brain dataset}.}
    \label{fig:allconcepts_brain}
\end{figure}

\begin{figure}[h!]
    \centering
    \includegraphics[width=1.0\linewidth]{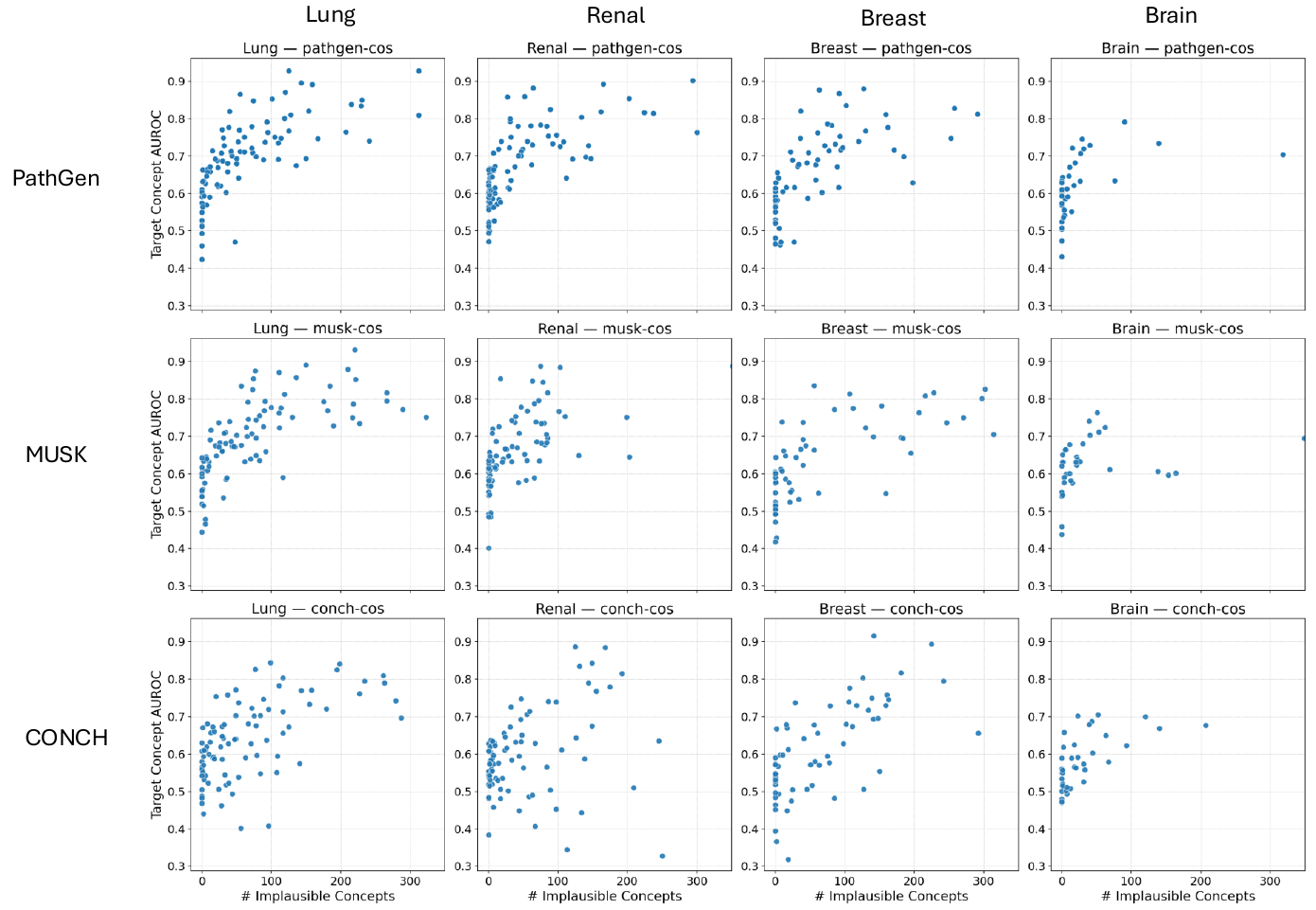}
    \caption{\textbf{Co-activation across all models and datasets}. We report the Number of Implausible Concepts (\textit{lower = better}) and the Target Concept AUROC (\textit{higher = better}) per evaluated concept. Across models and datasets, we observe that high concept predictability tends to coincide with high co-activation noise.}
    \label{fig:coactivation_all}
\end{figure}

\begin{figure}[h!]
    \centering
    \includegraphics[width=0.6\linewidth]{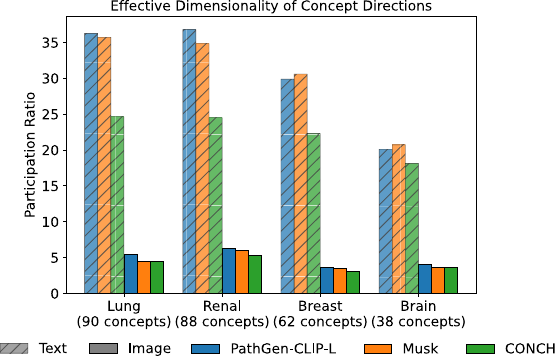}
    \caption{\textbf{Effective dimensionality of concepts in image and text embedding space}. In image space, we compute a concept direction vector as the difference between the centroids of the image embeddings of the positive (concept present) and the negative samples (concept absent). We then compute the participation ratio (PR) \cite{gao2017pr} of the L2-normalized direction vectors of all evaluated concepts per tissue type. Specifically, to account for noise, we obtain the concept direction vectors from two independent random halves of each concept’s positive and negative patches, and then measure their cross-half similarity via the Gram matrix. The resulting PR is computed from the eigenvalues of the symmetrized cross-half Gram matrix, yielding a noise-corrected estimate of the effective number of active concept-direction dimensions. In text embedding space, we compute the text embeddings of one correct concept bank atom per evaluated concept and center it by the mean text embedding of the whole concept bank. Again, we compute the participation ratio of the L2-normalized direction vectors of all evaluated concepts per tissue type. Across models and datasets, concept directions in image space are encoded in a low-dimensional manifold.}
    \label{fig:effective_dimensionality}
\end{figure}

\begin{figure}[h!]
    \centering
    \includegraphics[width=1.0\linewidth]{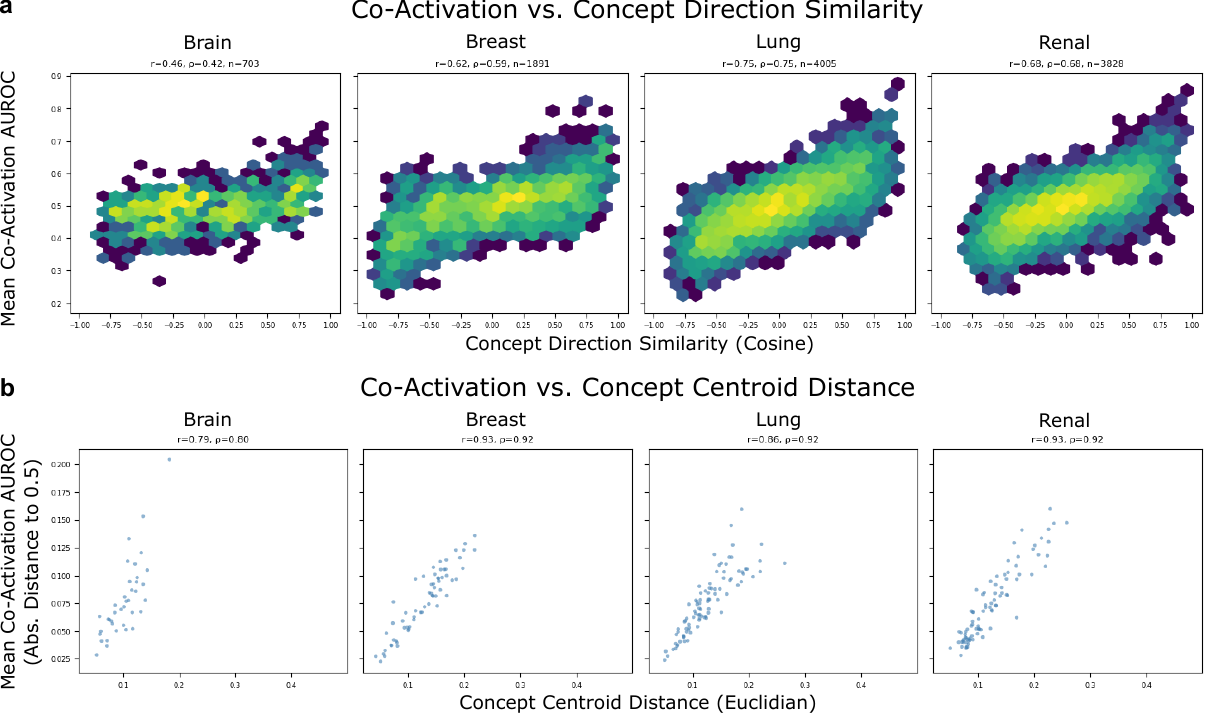}
    \caption{\textbf{Co-activation correlations for the PathGen model}. \textbf{a}~Correlations between the similarity of concept directions in image space and co-activation prediction scores. For each dataset, we consider all possible pairs of evaluated concepts (let their concept groups be $\bar{C}$, $\bar{C}'$). For each pair, we compute the cosine similarity between their image-space concept direction vectors (x-axis) as well as the mean concept prediction AUROC of all text vectors from $\bar{C}$ for evaluated concept $\bar{C}'$ and all text vectors from $\bar{C}'$ for evaluated concept $\bar{C}$ (y-axis). We report Pearson ($r$) and Spearman ($p$) correlations. We find that the similarity of the concept encoding correlates moderately to strongly with co-activation. \textbf{b}~Correlation between concept separability in image space and co-activation prediction scores. For each evaluated concept per dataset (let its concept group be $\bar{C}$), we compute the L2-distance between the centroid of the image embeddings of the positive and the negative samples (x-axis) as well as the mean concept prediction AUROC of all concept bank atoms not part of the concept group ($c' \notin \bar{C}$) for the evaluated concept (y-axis). We find that the concept separability in image space correlates strongly with co-activation.}
    \label{fig:coactivation_correlations}
\end{figure}

\FloatBarrier
\newpage

\section{Supplementary information: model improvement}
\label{apx:improvemnet}

\subsection{Implementation details}
\label{apx:improvement_details}

\paragraph{Sparsification.}

We follow the implementation in Lazard~et~al.~\cite{lazard2026ruby} and use an L1 penalty of $1.24 \cdot 10^{-4}$, leading to roughly 25 active concepts per image on average.

\paragraph{Finetuning.}

We compose a pipeline for robust finetuning of VLM image encoders with various controllable components. In the following, we describe our design choices in detail:
\begin{itemize}[leftmargin=9pt]
    \item
    \textbf{Data}. Per concept group, we randomly sample up to 200 representative patches for training and 50 for validation from the 70\% of the patients that were not used for benchmarking (see Sec.~\ref{sec:concept_labeling}). If less than 250 patches are available for a concept, we use all available patches for training (up to 200) and exclude the concept from the validation set.
    \item 
    \textbf{Layer freezing}. We explore three different layer freezing variants: training the last four encoder layers and the prediction head (``Trainable Head''), training the last four encoder layers but keeping the prediction head frozen (``Frozen Head''), and training only the prediction head (``Linear Probe''). Note that the prediction head is initialized with the text embeddings of the respective concepts, meaning that the Frozen Head can be viewed as a way to maintain image-text geometry.
    \item 
    \textbf{Loss function}. We create a one-hot target vector over the concept bank. As each sample represents a concept group, we set the labels for all concepts of this group to 1 (positive). All concepts that are co-present on the patch according to the concept labeling but not part of the target concept group are removed from the gradient computation. This is done for balancing: each concept should roughly be represented equally. All other concepts are labeled as 0 (negative). We then compute the BCE loss between the model prediction and these labels. We use dynamic positive weighting on each positively labeled dimension to maintain a target balance between positive and negative supervision. For sample $i$, we compute:
    \begin{align*}
    \text{per\_pos\_weight}_i
    = \text{bce\_pos\_weight} \times \frac{\text{num\_negative\_labels}_i}{\text{num\_positive\_labels}_i}
    \end{align*}
    where bce\_pos\_weight is a hyper-parameter that controls the ratio of positive-to-negative loss contribution. We evaluate $\text{bce\_pos\_weight} = 1.0$, which approximately balances the loss on concept presence and concept absence prediction, as well as $\text{bce\_pos\_weight} = 0.5$, which puts more emphasis on the model getting concept absence right. The logits are scaled by a learnable CLIP-style logit scale before sigmoid, which stabilizes BCE optimization because the cosine similarities of L2-normalized image/text embeddings are typically small in magnitude.
    \item
    \textbf{Robust finetuning / maintaining zero-shot capabilities}. After fine-tuning, the models are evaluated under a WiSE-FT \cite{wortsman2022wiseft} alpha sweep with $\alpha \in \{ 0.0, 0.25, 0.5, 0.75, 1.0 \}$. WiSE-FT performs a weighted average between the zero-shot and fine-tuned checkpoints: $\alpha = 0$ corresponds to the weights of the zero-shot model, while $\alpha = 1$ corresponds to the fully finetuned weights. Lipsum-FT \cite{nam2024lipsum} adds a regularization term during training to the BCE loss. The term minimizes the MSE between the cosine similarities between the text embeddings of random text probes to image embedding of (i) the frozen zero-shot encoder and (ii) the trained encoder. We follow the original paper and set the Lipsum-FT auxiliary loss weight to $1.0$. Note that Lipsum-FT and WiSE-FT can be combined.
    \item 
    \textbf{Zero-shot evaluation}. For measuring the capabilities of a finetuned model to solve zero-shot tasks that it has not been finetuned for, we evaluate the final checkpoints on the four SPIDER datasets \cite{nechaev2025spider} and TCGA-UT \cite{komura2022tcgaut}. Specifically, we sample 100 patches per class from the respective test sets, compute zero-shot predictions using the finetuned image and the frozen text encoder, and compute the balanced accuracy. Note that both SPIDER and TCGA-UT can be considered more coarse-grained tasks than concept prediction.
    \item 
    \textbf{Training details}. The model is trained for 10 epochs with AdamW, a learning rate of $3 \cdot 10^{-5}$, weight decay of 0.1, and a linear warmup over 5\% of training steps. The batch size is 64, and the prediction head is excluded from weight decay.
\end{itemize}

\subsection{Numerical results and error margins}
\label{apx:full_results_error_margins}

\begin{table}[h!]
    \centering
    \scriptsize
    \caption{\textbf{Numerical benchmark results with confidence intervals}. For each metric, we present the average of the four per-tissue means with 95\% confidence intervals computed through bootstrapping over the concepts.}
    \begin{tabular}{lccc}
    \toprule
     Method & Target Concept AUROC & \# Implausible Concepts & Margin@10 \\
     \midrule
    PathGen + FT (Trainable Head) & 0.740 [0.728, 0.751] & 96.8 [85.6, 110.7] & 0.0074 [0.0030, 0.0114] \\
    PathGen + FT (Frozen Head) & 0.715 [0.702, 0.727] & 86.0 [74.4, 103.0] & -0.0114 [-0.0175, -0.0062] \\
    PathGen & 0.664 [0.651, 0.676] & 58.3 [47.5, 76.9] & -0.0280 [-0.0349, -0.0216] \\
    MUSK & 0.655 [0.644, 0.667] & 64.9 [54.8, 77.1] & -0.0385 [-0.0456, -0.0316] \\
    CONCH & 0.606 [0.593, 0.618] & 53.3 [46.2, 61.4] & -0.0870 [-0.0968, -0.0781] \\
    Ensemble (PathGen + MUSK + CONCH) & 0.635 [0.624, 0.646] & 29.6 [24.4, 37.7] & -0.0313 [-0.0373, -0.0254] \\
    PathGen + FT (Frozen Head) + SpLiCE & 0.593 [0.583, 0.603] & 1.4 [1.2, 1.7] & -0.0048 [-0.0127, 0.0034] \\
    PathGen + FT (Trainable Head) + SpLiCE & 0.532 [0.527, 0.539] & 0.2 [0.1, 0.2] & -0.0144 [-0.0195, -0.0088] \\
    PathGen + SpLiCE & 0.547 [0.541, 0.554] & 0.4 [0.3, 0.6] & -0.0233 [-0.0291, -0.0170] \\
    \bottomrule
    \end{tabular}
    \label{tab:full_results_error_margins}
\end{table}

We compute confidence intervals through bootstrapping for all methods evaluated in Fig.~\ref{fig:improvement}.
The bootstrap is performed as follows: we redraw the concepts at random with replacement 10,000 times and recompute every mean on each redrawn set. The interval covers the range in which the result falls in 95\% of these redraws. We use the standard bias-corrected and accelerated (BCa) bootstrap interval, which is more accurate than the simple percentile interval for potentially skewed quantities such as the count of implausible concepts. We note that concepts are redrawn within each tissue, so every redrawn set keeps the original number of concepts per tissue. Furthermore, the same concepts are used for all methods to preserve the paired structure of the evaluation. The pooled mean is the average of the four per-tissue means, so that each tissue contributes equally regardless of how many concepts it contains.

The intervals are narrow: about $\pm 0.01$ for the pooled mean Target Concept AUROC. The finetuned checkpoints significantly increased the Target Concept AUROC (PathGen + FT (Trainable Head) $>$ PathGen + FT (Frozen Head) $>$ PathGen), reach a higher Margin@10 than PathGen, and have a higher Number of Implausible Concepts than PathGen. The Ensemble has markedly fewer implausible concepts than each of its three members. All SpLiCE variants have a significantly lower Target Concept AUROC than their non-SpLiCE counterparts, but PathGen + FT (Frozen Head) + SpLiCE has a significantly higher Target Concept AUROC than the other SpLiCE variants.

\subsection{Additional ensembling results}
\label{apx:ensembling_results}

\begin{figure}[h!]
    \centering
    \includegraphics[width=0.85\linewidth]{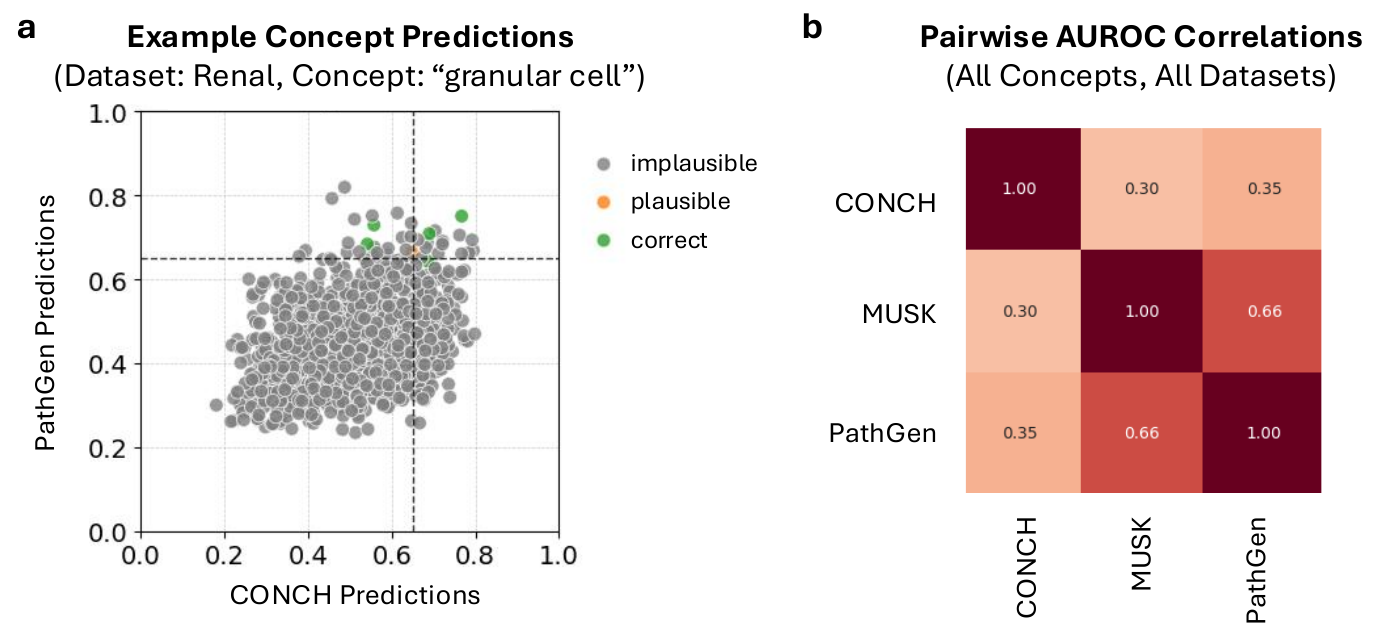}
    \caption{\textbf{Error correlations between different VLMs.} \textbf{a}~Concept prediction AUROCs of the PathGen and CONCH models for an arbitrarily selected evaluated concept from the renal benchmark dataset. Many incorrectly predicted concepts receive high prediction scores from only one of the two models. \textbf{b}~Pairwise Pearson correlations between the concept prediction scores of different VLMs, computed per concept and averaged across all concepts and datasets. Correlations between VLM predictions are weak to moderate.}
    \label{fig:ensembling}
\end{figure}

\FloatBarrier

\subsection{Additional finetuning results}
\label{apx:finetuning_results}

\begin{figure}[h!]
    \centering
    \includegraphics[width=1.0\linewidth]{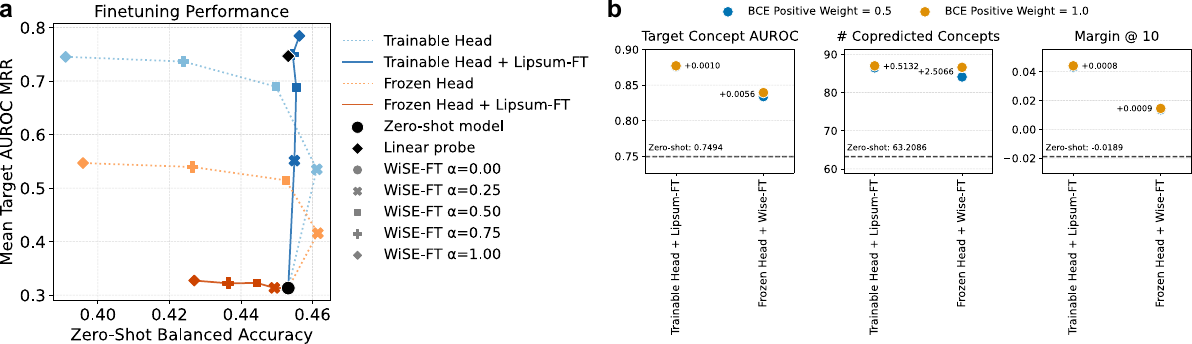}
    \caption{\textbf{Finetuning of the PathGen model}. \textbf{a}~Concept prediction performance (measured via mean reciprocal target concept rank, \textit{higher = better}) on the finetuning validation set compared to zero-shot balanced accuracy (\textit{higher = better}) across five datasets not directly related to concept prediction (4xSPIDER \cite{nechaev2025spider}, TCGA-UT \cite{komura2022tcgaut}). We use the target concept rank as a performance measure as it combines concept predictability and co-activation. WiSE-FT interpolation allows maintaining zero-shot accuracy while incurring only a small loss in concept prediction performance. Lipsum-FT improves both concept prediction and zero-shot performance, but only when combined with a trainable prediction head. Keeping the prediction head frozen considerably reduces concept performance gains. \textbf{b}~Effect of the BCE loss weighting. Putting more weight on getting the absent concepts right (BCE Positive Weight = 0.5) only slightly reduces absolute co-activation (\# Copredicted Concepts, i.e., any predicted concept with AUROC $>$ 0.65 not from the correct concept group; \textit{lower = better}) compared to more focus on getting the present concepts right (BCE Positive Weight = 1.0), but still increases absolute co-activation compared to the zero-shot model. We selected the two checkpoints with the following hyper-parameters for further evaluation: (i) Trainable Head + Lipsum-FT ($\alpha$~=~1.0, BCE~Positive~Weight~=~1.0); (ii) Frozen Head ($\alpha$~=~0.5, BCE~Positive~Weight~=~1.0).}
    \label{fig:finetuning}
\end{figure}

\FloatBarrier
\newpage

\section{Supplementary information: discovery experiments}
\label{apx:discovery}

\subsection{Details of the experimental setup}
\label{apx:discovery_details}

Parts of this section were adapted from Supplementary Section S.4 of Jamshidi~Idaji~et~al.~\cite{jamshidiidajiAttentionHeatmapsHow2026}, where all relevant details regarding datasets and models can be found.

\paragraph{Datasets.}

Camelyon16 \cite{bejnordi2017camelyon} contains 400 sentinel lymph node slides, with 160 carrying metastatic lesions of different sizes. The goal is to distinguish tumor-containing slides from normal tissue. The TCGA-HNSC HPV dataset contains 433 slides of head and neck squamous cell carcinoma (HNSC) with 43 from patients who tested positive for human papillomavirus (HPV) infection \cite{campbell2018tcgascc}. The overall survival (OS) dataset of TCGA-BRCA (breast invasive carcinoma) contains 1,096 patients with available survival data. All datasets were split at the patient level into five cross-validation folds.

\paragraph{Models and heatmaps.}

We used trained ABMIL models \cite{ilse2018attentionmil} with a Virchow2 backbone \cite{virchow2} from Jamshidi~Idaji~et~al.~\cite{jamshidiidajiAttentionHeatmapsHow2026}. For each dataset, we obtain five models from the different cross-validation folds, each coming with predictions on a different hold-out subset. For these hold-out predictions, we utilize the ``Single'' heatmaps, i.e., heatmaps created from observing the prediction score for individual tiles passed through the MIL model \cite{early2022shapmil}. The models achieved the following performance levels (mean and std.\ of five models, each):
\begin{itemize}[leftmargin=9pt]
    \item 
    Camelyon16: $1.00 \pm 0.00$ AUROC
    \item 
    TCGA-HNSC HPV: $0.92 \pm 0.04$ AUROC
    \item 
    TCGA-BRCA OS: $0.62 \pm 0.05$ C-Index
\end{itemize}

\paragraph{LLM evaluation.}

The top-30 ranked predicted concepts of all models are submitted to an LLM (GPT-5.2, Azure OpenAI, API version 2024-12-01-preview) that judges whether a concept provides specific evidence for the target class: a concept is labeled plausible only when it is both clinically reasonable for that class and sufficiently specific to reflect class-associated morphology, whereas broad descriptors such as nuclei, cytoplasm, or background tissue structure are marked implausible. Each LLM concept evaluation batch contains up to five candidate concepts; the assessment is repeated twice to reduce stochasticity, and a concept is retained as plausible if it is judged plausible in at least one pass, with missing or malformed responses defaulting to false.

\subsection{Interpretation of the predicted concepts}
\label{apx:discovery_interpretation}

In Camelyon16 (Fig.~\ref{fig:application}a), the concept prediction model identifies ``epithelial component'', ``cohesive cluster'', and ``solid nest'' as top morphologies for the metastasis class, capturing both cell-type (epithelial) and architectural (cohesive/nested growth) hallmarks of carcinoma in an otherwise non-epithelial lymphoid environment. ``Large nucleus'' and ``irregular nucleus'' reflect typical features of malignant cells relative to small lymphocytes. ``Ductal structure'' and ``signet'' may be subtype-specific tumor concepts (ductal and signet-ring carcinoma, respectively). ``Numerous mitotic figure'' is more ambiguous: while it reflects tumor proliferative activity, it could also be active in benign lymph node tissue. The regular lymph node tissue is adequately characterized by ``small lymphocyte'', ``mature fat'', ``lymphatics'', and ``blast cells'' / ``immunoblasts''.

The model also recovers known features with established support in HNSC: the basaloid phenotype (``basaloid'', ``scant cytoplasm'', ``high nuclear cytoplasmic ratio''), ``solid sheet'' (consistent with non-keratinizing growth), and elevated proliferation (``many mitoses'', ``numerous mitotic figure''). Some concepts were not expected in the HPV-positive class: ``irregular nucleus'' seems inconsistent with basaloid nuclei, while ``nuclear molding'' and ``rosette'' are terms that are more established neuroendocrine morphology. Similarly, ``yeast'' has no known direct connection to HPV-negativity. For overall survival in breast cancer, the highest-scoring predictions largely reconstruct the three components of Nottingham histologic grade \citep{rakha2008prognostic}: nuclear grade (low-risk: ``uniform cell'', ``small nucleus''; high-risk: ``pleomorphic nucleus''), mitotic count (high-risk: ``many mitoses''), and tubule/gland formation (low-risk: ``lumen'', ``small tubule'', ``ductal structure''; high-risk: ``haphazard arrangement''). ``Myoepithelial cell'' could reflect favorable invasion status (in situ rather than invasive disease). ``Epithelial proliferation'' is predicted for low risk, though proliferation is typically characteristic of all breast tumors. ``Hypocellular area'' is not an established high-grade marker, but it may correspond to necrosis or desmoplastic stromal reaction.

\subsection{Additional results}
\label{apx:discovery_results}

\newpage

\begin{figure}[h!]
    \centering
    \includegraphics[width=1.0\linewidth]{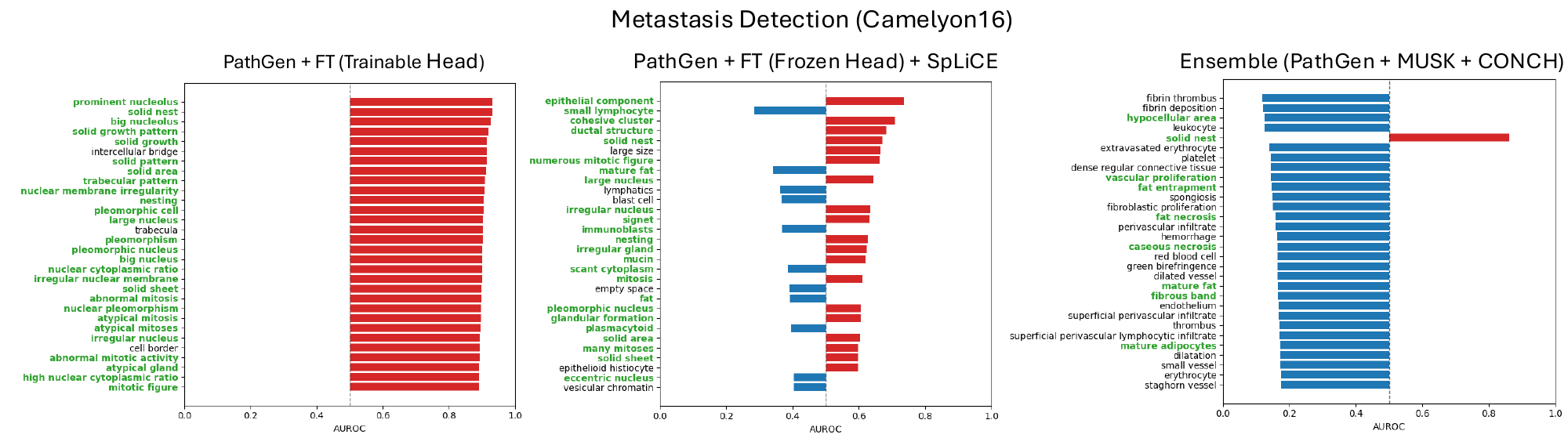}
    \caption{\textbf{Camelyon16 concept predictions}. We compare the concept predictions of three models for metastasis detection. Concepts marked in green were deemed as ``plausible predictions'' in the context of the task by an LLM (see App.~\ref{apx:discovery_details} for details).}
    \label{fig:discovery_camelyon}
\end{figure}

\begin{figure}[h!]
    \centering
    \includegraphics[width=1.0\linewidth]{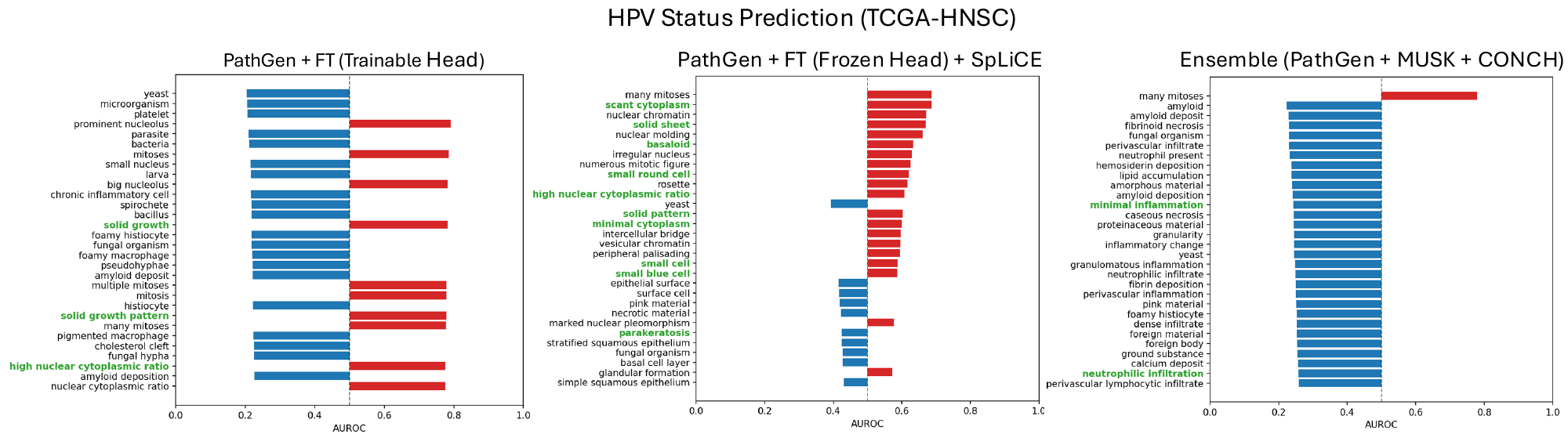}
    \caption{\textbf{TCGA-HNSC HPV concept predictions}. We compare the concept predictions of three models for HPV status prediction. Concepts marked in green were deemed as ``plausible predictions'' in the context of the task by an LLM (see App.~\ref{apx:discovery_details} for details).}
    \label{fig:discovery_hnsc_hpv}
\end{figure}

\begin{figure}[h!]
    \centering
    \includegraphics[width=1.0\linewidth]{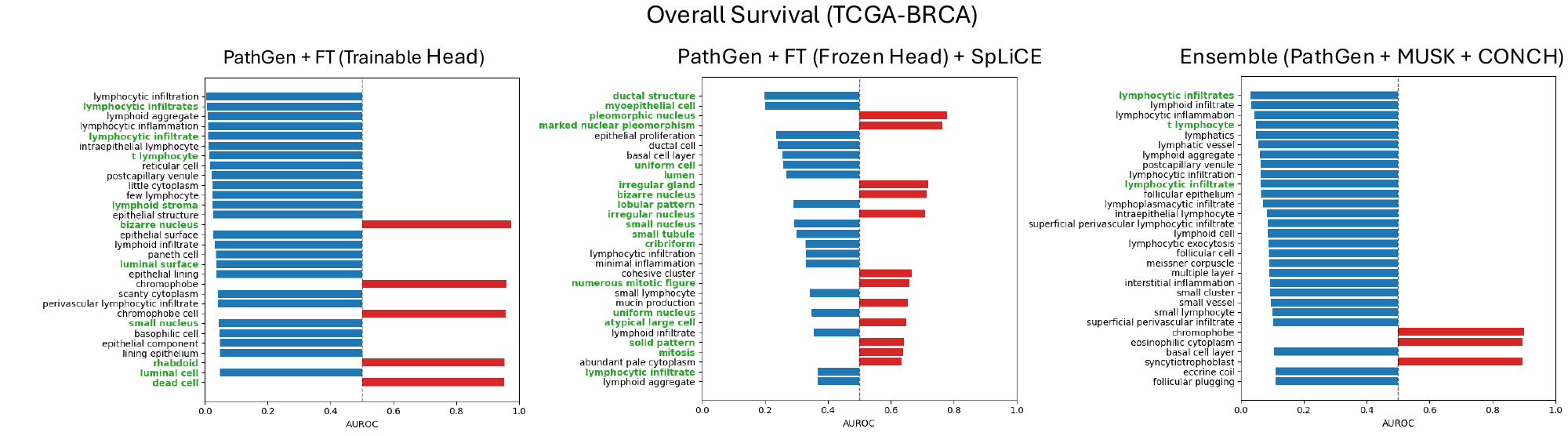}
    \caption{\textbf{TCGA-BRCA overall survival concept predictions}. We compare the concept predictions of three models for overall survival prediction. Concepts marked in green were deemed as ``plausible predictions'' in the context of the task by an LLM (see App.~\ref{apx:discovery_details} for details).}
    \label{fig:discovery_brca_os}
\end{figure}

\end{document}